\documentclass[letterpaper]{article} 
\usepackage[preprint]{aaai2027}
\usepackage[hyphens]{url}  
\usepackage{graphicx} 
\usepackage{natbib}  
\usepackage{caption} 
\usepackage{algorithm}
\usepackage{algorithmic}
\usepackage{booktabs}
\usepackage{amsmath}
\usepackage{amssymb}
\newcommand{\ours}{\textsc{RTI}}
\newcommand{\esoft}{e_{\mathrm{soft}}}
\newcommand{\ehard}{e_{\mathrm{hard}}}
\newcommand{\dnorm}{\lVert\Delta\rVert}
\newcommand{\pp}{\,\text{pp}}
\newcommand{\D}{\Delta}

\title{Residual Thinking Injection: Rethinking Soft Token Signals for {LLM} Reasoning Enhancement}

\author{
Xuanbo Su\equalcontrib\textsuperscript{\rm 1},
Guangyuan Dong\equalcontrib\corresponding\textsuperscript{\rm 2},
Tao Zhu\equalcontrib\corresponding\textsuperscript{\rm 3},
Hao Luo\equalcontrib\textsuperscript{\rm 4},\\
Jiahui Qu\textsuperscript{\rm 5},
Kaijie Chen\textsuperscript{\rm 6},
Xueyang Kang\textsuperscript{\rm 7},
Yeqiang Wang\textsuperscript{\rm 8,9},
Ling Huang\textsuperscript{\rm 4}
}
\affiliations{
\textsuperscript{\rm 1}Kuaikan Inc.\quad
\textsuperscript{\rm 2}National University of Singapore\quad
\textsuperscript{\rm 3}Jiangxi University of Finance and Economics\\
\textsuperscript{\rm 4}BaiRong Inc.\quad
\textsuperscript{\rm 5}London School of Economics and Political Science, University of London\\
\textsuperscript{\rm 6}University of Virginia\enspace
\textsuperscript{\rm 7}Nanyang Technological University\enspace
\textsuperscript{\rm 8}Shanghai Jiao Tong University\enspace
\textsuperscript{\rm 9}Shanghai Innovation Institute\\
suzhe4300@gmail.com, taozhustu@foxmail.com
}
\begin{document}
\maketitle
\pagestyle{plain}
\thispagestyle{plain}

\begin{abstract}
Autoregressive decoding collapses the soft next-token distribution into a single hard
token at every step, irreversibly discarding the model's uncertainty about alternative
continuations.
Recent training-free methods such as Soft Thinking re-inject this signal by replacing the
\emph{input embedding} with a soft mixture $\esoft$ and use an entropy-based
stopping rule. We center the mixture on the emitted embedding to obtain the
\emph{uncertainty differential} $\D = \esoft - \ehard$.
Our method, \textbf{Residual Thinking Injection} (\ours{}), adds $\alpha\D$ to the post-attention
residual stream of the first transformer block on the next decoding step.
The differential carries two components at once: a direction, pointing away from the committed
token toward the suppressed alternatives, and a self-scaling magnitude. In argmax-anchored probes, $\dnorm$ correlates with top-$K$ entropy
(Pearson $r{=}0.93$--$0.96$ across four model conditions).
\ours{} uses one development-tuned scalar $\alpha$ and requires no entropy threshold.
Across five seeds, AIME2025 pass@8 improves by $6.67$--$10.00\pp$ on three Qwen3 sizes
using coefficients selected on MATH500 development data. We also observe gains on
MATH500 and IFEval, including $5.0\pp$ and $3.3\pp$ on Llama-3.2-3B, respectively.
\par\noindent\url{https://github.com/TomySu404/ResidualThinking_Injection}
\end{abstract}

\section{Introduction}

An autoregressive language model computes, at every decoding step, a full distribution
over its vocabulary---and then throws almost all of it away.
Greedy decoding or sampling commits to one token and discards the model's relative
preferences among the alternatives it was considering.
The following forward pass consumes that token without direct access to the
previous ranking over alternatives. This interface motivates carrying
forward information about alternative continuations in chain-of-thought
generation~\cite{wei2023chainofthoughtpromptingelicitsreasoning,3666122.3666639}.

A line of recent training-free work tries to keep this signal alive.
Soft Thinking~\cite{zhang2025softthinkingunlockingreasoning} replaces the next input embedding with the
soft expectation $\esoft = \mathbb{E}_{P}[\mathrm{embed}(\cdot)]$, carrying the
distribution forward in a continuous concept space; Mixture of
Inputs~\cite{zhuang2025textgenerationdiscretetoken} forms a Bayesian posterior mixture over top-$p$ tokens.
COCONUT~\cite{hao2025traininglargelanguagemodels} similarly feeds continuous hidden states back as a latent
reasoning state, but requires training rather than acting purely at inference.
The soft expectation includes the emitted token whenever it is among
the candidates. Soft Thinking uses an entropy-based Cold Stop rule, and
MOI mixes candidate embeddings at the input. We instead ask what can be
gained by passing forward the offset from the emitted embedding.

\begin{figure*}[t]
\centering
\includegraphics[width=0.96\textwidth]{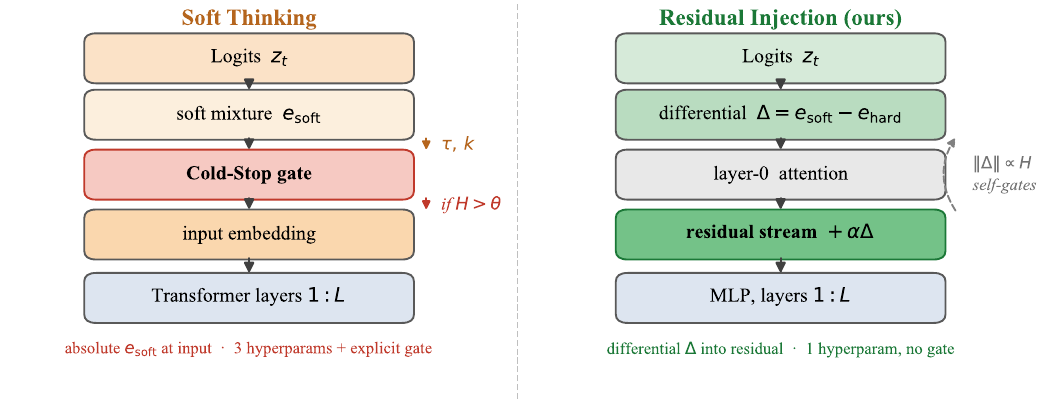}
\caption{Soft Thinking feeds the soft mixture into the input embedding.
\ours{} computes a differential from the logits and emitted token at step
$t$, then adds it after the first attention sublayer at step $t+1$.}
\label{fig:concept}
\end{figure*}

\paragraph{Our starting point.}
That last observation reframes the problem: we measure the soft expectation relative to the embedding of the emitted token. This is
exactly the \emph{uncertainty differential}
\[
   \D \;=\; \esoft - \ehard
       \;=\; \sum_{i} p_i\,\bigl(\mathrm{embed}(v_i) - \ehard\bigr),
\]
a probability-weighted sum of how each contending token differs from the committed one
(greedy $\arg\max$ or sampled), keeping only the suppressed alternatives.
Crucially, $\D$ encodes not just \emph{how much} the model hesitated, which the scalar
entropy $H$ already captures, but \emph{in which direction}: a vector pointing toward the
centroid of the candidate concepts the model was actively weighing.
Under the linear representation hypothesis~\cite{park2024linearrepresentationhypothesisgeometry}, a difference of
embeddings is a meaningful semantic direction, so $\D$ should point toward the region of
vocabulary the model considered but did not pick.
This mirrors soft-label knowledge distillation~\cite{hinton2015distillingknowledgeneuralnetwork},
whose non-top-1 probability mass encodes relational structure among concepts; here the
``teacher'' is the model's own live distribution, read off logits already computed and
otherwise discarded: no extra forward pass, no training.

\paragraph{Magnitude of the differential.}
In the argmax-anchored probes, $\dnorm$ correlates with top-$K$ entropy
at Pearson $r=0.93$--$0.96$. The injected differential becomes small as
the soft mixture concentrates on the emitted token. This property lets
us apply the update without a tokenwise entropy threshold.

\paragraph{Residual Thinking Injection.}
\textbf{Residual Thinking Injection} (\ours{}) adds $\alpha\D$ at each step to the
post-attention residual stream of the first transformer block, just before its
MLP: the \emph{layer~0} stream, following~\cite{elhage2021mathematical} (Fig.~\ref{fig:concept}).
Adding a vector to the residual stream is the mechanism behind activation
steering~\cite{turner2024steeringlanguagemodelsactivation,rimsky-etal-2024-steering,zou2025representationengineeringtopdownapproach};
\ours{} differs in that the vector is not fixed and precomputed but derived per step from
the model's own live distribution. Adding the differential after the first attention sublayer exposes it to the
first MLP and later blocks. A single coefficient $\alpha$ scales all updates.

\paragraph{Contributions.}
\begin{itemize}
\item We identify the \emph{differential} $\D=\esoft-\ehard$, rather than the absolute
      soft expectation, as an effective signal to inject, and show it exhibits an
      uncertainty-linked gating effect via the $\dnorm$--$H$ coupling---reducing the need for the
      explicit gating and hyperparameters of prior work.
\item We introduce \ours{}, which injects $\D$ into the layer-0 residual stream with a
      single scalar $\alpha$ at $O(Kd)$ per step ($12.7\%$ wall-clock overhead in our setup, the lowest
      among the compared methods; Table~\ref{tab:cost}), and motivate the injection point theoretically and empirically.
\item We evaluate six models (plus two larger-model checks) over five
      benchmarks. Matched controls vary the signal and injection site,
      and repeated AIME2025 runs quantify gains with a frozen coefficient.
\end{itemize}

\section{Related Work}

\paragraph{Continuous, soft, and latent token signals.}
Soft Thinking~\cite{zhang2025softthinkingunlockingreasoning} feeds $\esoft$ as the next input embedding;
MOI~\cite{zhuang2025textgenerationdiscretetoken} mixes top-$p$ tokens via a Bayesian posterior, one instance of the
broader mixture-of-tokens generation framework~\cite{jain2025learningreasonmixturetokens}; and
\citeauthor{wu2025llmssinglethreadedreasonersdemystifying}~\shortcite{wu2025llmssinglethreadedreasonersdemystifying} diagnose that top-1
dominance makes vanilla soft embeddings collapse into greedy decoding and
suppress alternative paths. A parallel line addresses the discrete-train/soft-infer mismatch
with \emph{training}: soft concept mixing~\cite{wang2025improvinglatentreasoningllms} learns the injection via
RL. \ours{} is training-free and departs on three axes: it injects the \emph{differential}
$\D$ rather than the absolute $\esoft$, acts on the \emph{residual stream} rather than the
input embedding, and uses the raw differential norm to scale the update.

\paragraph{Residual-stream steering.}
Activation addition~\cite{turner2024steeringlanguagemodelsactivation}, contrastive activation
addition~\cite{rimsky-etal-2024-steering}, and representation
engineering~\cite{zou2025representationengineeringtopdownapproach} add fixed, pre-computed vectors to
intermediate activations; ROAST~\cite{su2026roast} estimates one direction per concept from offline
rollouts; and DyLaR~\cite{Lv_Wang_Hong_Du_Wu_Gao_Zhou_Zhang_2026} accumulates a latent residual from
\emph{prior hidden states} and switches between discrete and latent modes. SPREAD~\cite{khanh2026spread}
optimizes activation steering vectors jointly across trajectories to increase diversity. \ours{} differs at the
vector's source: rather than a precomputed or history-accumulated direction, it reads a fresh
per-step $\D$ off the \emph{current} output distribution (the signal just discarded), no switching.

\paragraph{Inference-time reasoning.}
Test-time scaling~\cite{snell2024scalingllmtesttimecompute}, chain-of-thought~\cite{wei2023chainofthoughtpromptingelicitsreasoning},
self-consistency~\cite{wang2023selfconsistencyimproveschainthought}, and process
verifiers~\cite{lightman2023letsverifystepstep} improve reasoning by sampling or aggregating across
trajectories. \ours{} is complementary: it improves a \emph{single} trajectory from the
inside, at each step.

\paragraph{Decoding, distribution shaping, and distillation.}
The linear representation hypothesis~\cite{park2024linearrepresentationhypothesisgeometry} and residual-stream
analyses~\cite{olsson2022incontextlearninginductionheads,elhage2022toymodelssuperposition} establish that semantic
features are directions---grounding our treatment of $\D$ as a semantic offset injected
after attention in the first block.
Nucleus sampling~\cite{holtzman2020curiouscaseneuraltext} and speculative
decoding~\cite{leviathan2023fastinferencetransformersspeculative} use the distribution to choose or verify
tokens but still commit and discard; soft-label distillation~\cite{hinton2015distillingknowledgeneuralnetwork}
exploits the non-top-1 mass, but only as a training target. \ours{} is the test-time
analogue, carrying the suppressed residual $\D$ forward without any weight update.

\section{Method}

\subsection{The Uncertainty Differential}
Let $E\in\mathbb{R}^{|\mathcal{V}|\times d}$ be the token embedding matrix.
At step $t$ the model emits logits $\mathbf{z}_t$ and the raw distribution
$P_t=\mathrm{softmax}(\mathbf{z}_t)$. Let $v_1,\dots,v_K$ be the top-$K$ tokens by logit. We
take the token actually emitted at this step, $v_t$, as the reference anchor, with embedding
$\ehard=E[v_t]$ (matching $v_t,\ehard$ in Alg.~\ref{alg:resinj}, line~\ref{alg:anchor}).
Defining the anchor by the selected token, rather than the mode, keeps the method general:
$v_t{=}\arg\max_v P_t(v)$ under greedy decoding and whatever token is drawn under
temperature/top-$p$ sampling, so the differential is always measured against the committed
path. We define the soft expectation over the top-$K$ tokens and the differential as
\begin{equation}
\esoft=\frac{\sum_{i=1}^{K}P_t(v_i)\,E[v_i]}{\sum_{i=1}^{K}P_t(v_i)},
\qquad
\D_t=\esoft-\ehard ,
\label{eq:delta}
\end{equation}
as computed in Alg.~\ref{alg:resinj} (lines~\ref{alg:esoft}--\ref{alg:delta}).
Rewriting $\D_t=\sum_i \tilde p_i\,(E[v_i]-\ehard)$, with renormalized top-$K$ weights
$\tilde p_i=P_t(v_i)/\sum_{j=1}^{K}P_t(v_j)$, makes the design explicit: $\D_t$ is a
weighted sum of \emph{offsets from the anchor}. The selected token's
offset is zero. When $P_t$ concentrates on $v_t$, $\D\!\to\!0$.
\ours{} thus composes with standard sampling: it edits only the residual stream that
produces the next distribution, anchored on whichever token is drawn.

\subsection{Injection at the First-Block Residual Stream}
The differential for step $t$ becomes available only after that step's forward pass, since
it is computed from $P_t$; \ours{} therefore injects in lockstep with the autoregressive
input, adding $\D_{t-1}$ to the layer-0 residual stream of the pass that consumes $v_{t-1}$.
Let $\mathbf{h}^{(0)}_t$ be the residual state at layer~0 (the first transformer block) after
its attention sublayer and before its MLP.
\begin{equation}
\tilde{\mathbf{h}}^{(0)}_t=\mathbf{h}^{(0)}_t+\alpha\,\D_{t-1},
\label{eq:inject}
\end{equation}
with a single scalar $\alpha>0$; the MLP and layers $1{:}L$ then proceed unchanged. This
adds no extra forward passes, since $\D_t$ is computed from logits the model already produces,
so the cost is a single $O(Kd)$ update per step ($\D_0{=}\mathbf{0}$ at the first step).
The full procedure is listed in Algorithm~\ref{alg:resinj}.

\begin{algorithm}[t]
\caption{\ours{}: injection in lockstep with the autoregressive input}
\label{alg:resinj}
\begin{algorithmic}[1]
\REQUIRE scalar $\alpha$; top-$K$; inject phase $\mathcal{P}$
\STATE $\D \leftarrow \mathbf{0}$ \COMMENT{no signal available before the first step}
\FOR{each decoding step $t$}
  \STATE \textbf{During the layer-0 forward} (post-attn, pre-MLP):
  \STATE \quad $\tilde{\mathbf{h}}^{(0)}_t\leftarrow\mathbf{h}^{(0)}_t+\alpha\D$ \textbf{ if } $t\in\mathcal{P}$ \textbf{ else } $\mathbf{h}^{(0)}_t$
  \STATE Finish the forward pass; obtain logits $\mathbf{z}_t$, $P_t{=}\mathrm{softmax}(\mathbf{z}_t)$
  \STATE Emit token $v_t$ by the decoding rule
  \STATE \COMMENT{Update $\D$ from $P_t$ for use at the \emph{next} step:}
  \STATE $\ehard\!\leftarrow\!E[v_t]$ \COMMENT{embedding of the emitted token = reference anchor} \label{alg:anchor}
  \STATE $\esoft\!\leftarrow\!\bigl(\sum_{i=1}^{K}P_t(v_i)E[v_i]\bigr)\big/\bigl(\sum_{i=1}^{K}P_t(v_i)\bigr)$ \label{alg:esoft}
  \STATE $\D\leftarrow\esoft-\ehard$ \label{alg:delta}
\ENDFOR
\end{algorithmic}
\end{algorithm}

We inject after the first attention sublayer so that the current block's
attention uses the ordinary input while its MLP and subsequent blocks
receive the update. For models that emit an explicit reasoning chain,
we inject only during thinking, where the median norm in the Qwen3-4B
probe is $1.58\times$ that of the answer phase (Fig.~\ref{fig:mechanism}c).
For non-thinking models we inject throughout generation.

\subsection{The Single Hyperparameter}
For each (model, benchmark) we pick $\alpha$ from the grid
$\alpha\in\{0.02,0.03,0.5,1,3,5\}$ on the dev split, reporting on held-out test. $\alpha$ is the only value searched;
$K{=}8$, layer~0, and the phase policy are fixed once for all models and tasks, and no gate
or threshold is introduced.

\subsection{Theoretical Motivation}
\label{sec:theory}
Three properties describe the magnitude and direction of the update.

\paragraph{P1 (Anchor mass and update magnitude).}
Let $a$ be the emitted token, $q(v)$ the top-$K$ weights extended by zero
outside the mixture, and $\epsilon=1-q(a)$. Then
\begin{align}
 \D&=\sum_{v\ne a}q(v)(E[v]-E[a]),\\
 \dnorm&\leq\sum_{v\ne a}q(v)\|E[v]-E[a]\|
      \leq \epsilon D_{\max},
 \label{eq:selfgate}
\end{align}
where $D_{\max}$ bounds the pairwise embedding distances. Thus the
norm vanishes as the mixture concentrates on the emitted token.
For an anchor sampled from distribution $\pi$, the expected norm is
bounded by $D_{\max}(1-\sum_v \pi(v)q(v))$, which reduces to the
Gini-impurity bound if $\pi=q$.

The Shannon entropy of the top-$K$ distribution can also be decomposed by
the anchor mass. For $\epsilon>0$, let $H_{\mathrm{alt}}$ be the entropy
of the probabilities $q(v)/\epsilon$ for $v\ne a$. Then
\begin{equation}
 H=-(1-\epsilon)\log(1-\epsilon)-\epsilon\log\epsilon
    +\epsilon H_{\mathrm{alt}}.
 \label{eq:entropy}
\end{equation}
Entropy depends on how the alternative mass is distributed, while
the norm depends on the geometry of the alternative embeddings.
Equation~\eqref{eq:selfgate} bounds the norm. The measured
entropy--norm relationship is reported below.

\paragraph{P2 (First-order effect of direction).}
For a differentiable downstream readout $g$ at residual state $h$,
\[
 g(h+\delta)-g(h)=\nabla g(h)^\top\delta+o(\|\delta\|).
\]
Writing $\delta=r\hat u$, the leading term is
$r\langle\nabla g(h),\hat u\rangle$. At the same scale, opposite
directions have opposite first-order effects. A perturbation with
zero conditional mean at $h$ has zero expected linear term:
\begin{equation}
 \mathbb E[\nabla g(h)^\top\delta\mid h]
   =\nabla g(h)^\top\mathbb E[\delta\mid h]=0.
 \label{eq:noise}
\end{equation}
The directional derivative along $\D$ depends on the current state
and the readout. We compare the differential with matched-norm
alternatives in the ablation study.

\paragraph{P3 (Centroid of the alternatives).}
For $\epsilon>0$, let $c=\sum_{v\ne a}q(v)E[v]/\epsilon$ be the
weighted centroid excluding the anchor. It minimizes
$\sum_{v\ne a}q(v)\|u-E[v]\|^2$ over $u$, and
\[
 \esoft=(1-\epsilon)E[a]+\epsilon c,\qquad
 \D=\epsilon(c-E[a]).
\]
The identity separates the total alternative mass from the direction to
the alternative centroid. Offsets can reinforce or cancel. The centroid
describes the distribution over tokens, while the downstream effect on
accuracy remains an empirical question.

\paragraph{Computational cost.}
\ours{} computes $\esoft$ from logits the model already produces: an $O(Kd)$ weighted sum
over the top-$K$ embeddings against $O(|\mathcal{V}|d)$ for the vocabulary projection, so the
added FLOPs and memory are negligible. End-to-end the decode-loop intervention adds a
$12.7\%$ wall-clock overhead (Qwen3-8B/MATH500, single H200; Table~\ref{tab:cost})---the
lowest among the compared methods in this setup, which add $+42$--$48\%$.

\begin{figure*}[t]
\centering
\includegraphics[width=0.98\textwidth]{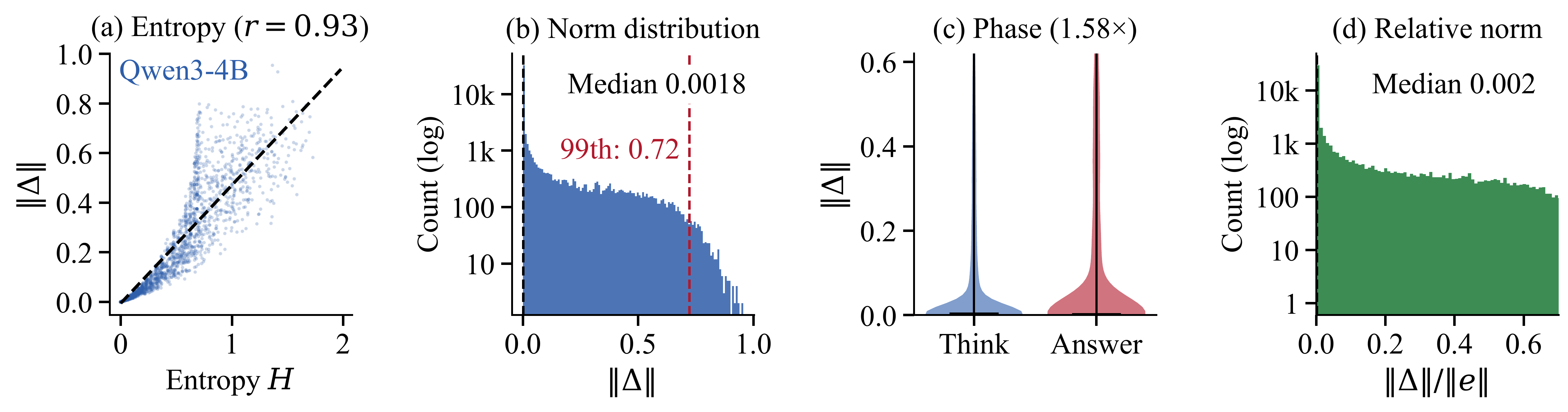}
\caption{Differential norms in the Qwen3-4B thinking-mode probe.
(a) Top-$K$ entropy and the argmax-anchored differential norm.
(b) Distribution of norms. (c) Distributions of positive norms in the
thinking and answer spans. (d) Norm relative to the anchor embedding.}
\label{fig:mechanism}
\end{figure*}

\section{Empirical Analysis of the Differential}
\label{sec:mechanism}

We extract logits on sampled HumanEval outputs and use the highest-logit
token as the anchor for the diagnostics in this section. The decoding
experiments use the actually emitted token as the anchor.

\paragraph{Differential norm and entropy (P1).}
Across 181,023 positions from four model conditions, $\dnorm$ correlates
with top-$K$ Shannon entropy at Pearson $r=0.93$--$0.96$.
Figure~\ref{fig:mechanism} illustrates the relationship in thinking-mode
Qwen3-4B. The norm has median $0.00184$ and a 99th percentile of about
$0.72$. This association motivates the use of the raw differential norm
and admits exceptions at individual steps.

The scale also depends on the generation phase. In the thinking-mode
Qwen3-4B probe, the median norm is $1.58\times$ larger in the reasoning
span than in the answer span. The phase medians use all 51,999 thinking positions and 5,240 answer
positions (Fig.~\ref{fig:mechanism}c). For
the larger Qwen3.5-27B and 35B-A3B models, the HumanEval diagnostics
give correlations of 0.9502 and 0.9418, respectively, while the median
ratios of differential to anchor norm are $5.4\times10^{-5}$ and
$4.1\times10^{-4}$. The two models show similar entropy correlations
at different typical update scales.

\paragraph{$\D$ points to a coherent neighborhood of alternatives (P3).}
At the top 20\% of positions by differential norm, the top-$K$ candidate
embeddings have higher mean pairwise cosine than equal-size random sets.
The candidate-to-random ratios are $11.6\times$ (GLM-4-9B), $5.6\times$
(Qwen3-8B), and $1.4\times$ (Qwen3-4B). Candidate sets are more
concentrated than random in $68$--$100\%$ of retained positions.
The random sets provide a reference for each embedding space: for example,
Qwen3-4B has mean cosine 0.1246 for the candidate sets and 0.0883
for the random sets, whereas GLM-4-9B has 0.0590 and 0.0051.
The candidate sets therefore need not have the same absolute cosine
to be more concentrated than their respective random sets.

\paragraph{$\dnorm$ appears to track exploratory uncertainty rather than error.}
Consistent with P1, $\dnorm$ seems to reflect hesitation more than error. The highest-$\dnorm$
steps we inspect tend to cluster on \emph{wording} (``robust'' vs.\ ``clean''), \emph{reasoning
branches} (``But wait'' vs.\ ``Perhaps''), and \emph{formatting}: the meaning-preserving
variation that semantic-uncertainty work isolates from
error~\cite{kuhn2023semanticuncertaintylinguisticinvariances}. The trajectory-level mean norm does not clearly separate correct and
incorrect HumanEval outputs (Welch $t=1.06$, $p=0.293$ in our probe),
consistent with a distinction between uncertainty and correctness
\cite{kadavath2022languagemodelsmostlyknow}.

\section{Experiments}

\paragraph{Setup.}
We evaluate six models spanning three families: Qwen3~\cite{yang2025qwen3technicalreport}
(0.6B/4B/8B, thinking), LLaMA~\cite{grattafiori2024llama3herdmodels} (3.2-3B, 3.1-8B, non-thinking), and
GLM-4-9B-Chat~\cite{glm2024chatglmfamilylargelanguage}, served with vLLM~\cite{kwon2023efficientmemorymanagementlarge}.
We add two ${>}10$B models (Qwen3.5-27B, Qwen3.5-35B-A3B) on a subset of benchmarks as a scaling
check. We test on five
benchmarks across three task families: \emph{math} (MATH500~\cite{hendrycks2021measuringmathematicalproblemsolving},
AIME2025~\cite{dekoninck2026benchmarksmatharenaevaluationplatform}, pass@8), \emph{code}
(HumanEval (HEval)~\cite{chen2021evaluatinglargelanguagemodels}, MBPP~\cite{austin2021programsynthesislargelanguage}), and
\emph{instruction-following} (IFEval~\cite{zhou2023instructionfollowingevaluationlargelanguage}).
Math and code use thinking mode with think-phase injection; IFEval uses no-thinking mode
with generation-phase injection.
The development and test splits and decoding settings are given
in Table~\ref{tab:decode}. The MATH500 and IFEval splits use
seed 42, with 100 development examples each. MBPP uses the
official split with 90 development examples. We sample with
top-$k=20$ on all five tasks. The mixture width $K$ is separate
from this sampling parameter.

\ours{} fixes $K{=}8$ and selects $\alpha$ on the dev split, reporting only on held-out test.
AIME2025 is reported with \emph{pass@8} (at least one of eight samples is correct).
AIME2025 ($n{=}30$) reuses the
$\alpha^\star$ selected on the MATH500 dev split, and HumanEval the one selected on MBPP-dev.

\begin{table*}[t]
\centering
\begin{tabular}{llrrrrrl}
\toprule
Benchmark & Coefficient source & Test examples & Max tokens & $T$ &
 Top-$p$ & Presence penalty & Metric \\
\midrule
MATH500 & MATH500 dev & 400 & 8{,}192 & 0.6 & 0.95 & 0.0 & Accuracy \\
AIME2025 & MATH500 dev & 30 & 16{,}384 & 0.7 & 0.80 & 1.5 & Pass@8 \\
HumanEval & MBPP dev & 164 & 4{,}096 & 0.6 & 0.95 & 0.0 & Pass@1 \\
MBPP & MBPP dev & 500 & 4{,}096 & 0.6 & 0.95 & 0.0 & Pass@1 \\
IFEval & IFEval dev & 441 & 4{,}096 & 0.7 & 0.80 & 1.5 & Accuracy \\
\bottomrule
\end{tabular}
\caption{Standard benchmark settings. $T$ is sampling temperature. Qwen3
uses thinking mode on math and code and disables it on IFEval. The larger
Qwen3.5 models use the separate transfer setup described below.}
\label{tab:decode}
\end{table*}

\paragraph{Compared methods.}
We compare \ours{} against three training-free inference-time methods that also reuse the
soft distribution: \emph{Soft Thinking}~\cite{zhang2025softthinkingunlockingreasoning},
\emph{Gumbel-Softmax}~\cite{wu2025llmssinglethreadedreasonersdemystifying}, and \emph{MOI}~\cite{zhuang2025textgenerationdiscretetoken}.
For a fair comparison, every method (baselines included) is grid-searched on the dev split
over the hyperparameter ranges prescribed in its own paper and reported with its dev-best
configuration on held-out test: Soft Thinking over an $80$-cell grid (top-$n$, Cold-Stop
$\tau$, Cold-Stop patience $k$), Gumbel-Softmax over a $70$-cell grid (Dirichlet $\gamma$, Gumbel $\tau$), and
MOI over $6$ values of $\beta$, whereas \ours{} sweeps a single scalar $\alpha$ over $6$ values
(Table~\ref{tab:cost}).

\subsection{Main Results: Comparison with Inference-Time Methods}
Table~\ref{tab:main} compares all four methods on the Qwen3 family across MATH500,
AIME2025, MBPP, and HumanEval.
\ours{} improves MATH500 and HumanEval over ordinary decoding across the
three Qwen3 models. MOI leads on 0.6B HumanEval and 8B MBPP. In the
single-seed AIME2025 comparison, \ours{} leads on 0.6B and 8B and
ties Gumbel-Softmax and MOI on 4B.

\begin{table}[tb]
\centering
\setlength{\tabcolsep}{3.5pt}
\small
\begin{tabular}{llcccc}
\toprule
& Method & MATH500 & AIME & MBPP & HEval \\
\midrule
\rotatebox{90}{0.6B}
& baseline      & 65.42 & 30.00 & 38.13 & 50.81 \\
& Soft Thinking & 65.58 & 20.00 & \textbf{39.33} & 51.36 \\
& Gumbel        & 65.33 & 33.33 & 38.07 & 51.42 \\
& MOI           & 67.08 & 30.00 & 35.93 & \textbf{53.25} \\
& \ours{}       & \textbf{68.08} & \textbf{40.00} & 38.53 & 52.64 \\
\midrule
\rotatebox{90}{4B}
& baseline      & 86.83 & 66.67 & 71.33 & 81.91 \\
& Soft Thinking & 85.23 & 66.67 & 67.87 & 83.94 \\
& Gumbel        & 84.92 & \textbf{73.33} & 68.27 & 83.13 \\
& MOI           & 86.17 & \textbf{73.33} & 71.67 & 84.55 \\
& \ours{}       & \textbf{87.42} & \textbf{73.33} & \textbf{72.33} & \textbf{86.79} \\
\midrule
\rotatebox{90}{8B}
& baseline      & 83.58 & 70.00 & 69.13 & 85.57 \\
& Soft Thinking & 82.75 & 66.67 & 69.00 & 82.52 \\
& Gumbel        & 83.46 & 70.00 & 69.47 & 79.17 \\
& MOI           & 83.92 & 73.33 & \textbf{73.53} & 84.35 \\
& \ours{}       & \textbf{84.17} & \textbf{76.67} & 71.13 & \textbf{86.99} \\
\bottomrule
\end{tabular}
\caption{Qwen3 benchmark comparison (\%). MATH500, MBPP, and
HEval (HumanEval) average single-generation accuracy over seeds 46--48.
AIME reports pass@8 for seed 46. Bold marks the highest scores within each model.}
\label{tab:main}
\end{table}

\paragraph{Repeated AIME2025 evaluation.}
We repeat the baseline and \ours{} on all three Qwen3 models with seeds
46--50, eight samples per question and the MATH500 development coefficient
frozen. The gain is positive in all 15 model--seed pairs
(Table~\ref{tab:aime}). Paired 95\% intervals use 10,000 bootstrap
resamples of the 30 questions, retaining the outputs of all five
seeds for each resampled question. Table~\ref{tab:aime-by-seed}
shows the underlying solved-question counts. The average improvement
is two to three more solved questions per seed.

\begin{table}[tb]
\centering
\begin{tabular}{lrrr}
\toprule
Qwen3 & Base & RTI & Gain [95\% CI] \\
\midrule
0.6B & 29.33 & 39.33 & $10.00\ [4.00,16.00]$ \\
4B   & 66.00 & 73.33 & $7.33\ [3.33,10.00]$ \\
8B   & 69.33 & 76.00 & $6.67\ [2.67,10.67]$ \\
\bottomrule
\end{tabular}
\caption{AIME2025 over five seeds. Mean pass@8 (\%) and paired gains
in percentage points. RTI uses the coefficient from MATH500 development data.}
\label{tab:aime}
\end{table}

\begin{table}[tb]
\centering
\begin{tabular}{crrr}
\toprule
Seed & Qwen3-0.6B & Qwen3-4B & Qwen3-8B \\
\midrule
46 & $9\to12$ & $20\to22$ & $21\to23$ \\
47 & $8\to11$ & $19\to21$ & $20\to22$ \\
48 & $9\to13$ & $21\to23$ & $22\to23$ \\
49 & $8\to11$ & $20\to23$ & $21\to24$ \\
50 & $10\to12$ & $19\to21$ & $20\to22$ \\
\bottomrule
\end{tabular}
\caption{Solved AIME2025 questions by seed (baseline $\to$ RTI;
30 questions per seed). A question is solved if any of its eight
generations is correct.}
\label{tab:aime-by-seed}
\end{table}

\paragraph{Paired accuracy on Qwen3-4B.}
Table~\ref{tab:paired} uses the same question-clustered protocol over
three seeds. On HumanEval, 28 of 492 paired generations change from
incorrect to correct and four change from correct to incorrect,
for a gain of $4.88\pp$. On MBPP, the interval includes zero.

\begin{table}[tb]
\centering
\small
\setlength{\tabcolsep}{4pt}
\begin{tabular}{lrrr}
\toprule
Task & Fixed & Broken & Gain [95\% CI] \\
\midrule
HumanEval & 28 & 4 & $4.88\ [3.25,6.50]$ \\
MATH500 & 15 & 8 & $0.58\ [0.10,1.08]$ \\
MBPP & 22 & 7 & $1.00\ [-0.20,2.13]$ \\
\bottomrule
\end{tabular}
\caption{Paired Qwen3-4B results. Fixed and broken count opposite changes
in correctness over three seeds. Gains are in percentage points.}
\label{tab:paired}
\end{table}

\paragraph{Efficiency side-effect.}
On MATH500, \ours{} also shortens the reasoning trace: average total tokens drop by
$3.5\%$/$0.7\%$/$0.9\%$ on Qwen3-0.6B/4B/8B ($3{,}731\!\to\!3{,}599$ on 0.6B). The reductions on 4B and 8B are below one percent.

\paragraph{Cost and hyperparameter complexity.}
\ours{} keeps the tuning burden minimal (Table~\ref{tab:cost}): Soft Thinking searches
$80$ grid cells and Gumbel-Softmax $70$, whereas \ours{} sweeps a single scalar $\alpha$
over $6$ values, matching MOI's $6$---a dev sweep
($1{,}489$\,s) $11.1\times$/$9.8\times$ faster than Soft Thinking/Gumbel-Softmax. At
inference, \ours{} adds $12.7\%$ over baseline, versus $+42$--$48\%$ for input-embedding
methods in this implementation.

\begin{table}[tb]
\centering
\setlength{\tabcolsep}{3pt}
\small
\begin{tabular}{lccccc}
\toprule
Method & Tuned & Grid & Per-step & Infer.\ (s) & Sweep (s) \\
\midrule
baseline       & -- & --  & --        & 476.4 & -- \\
Soft Thinking  & 3  & 80  & $O(nd)$   & 704.9 & 16{,}463 \\
Gumbel-Softmax & 2$^\dagger$ & 70$^\dagger$ & $O(nd)$ & 706.5 & 14{,}645 \\
MOI            & \textbf{1}$^\ddagger$ & \textbf{6}  & $O(|\mathcal{V}|d)$ & 678.3 & 1{,}578 \\
\ours{}        & \textbf{1} & \textbf{6} & $O(Kd)$ & \textbf{536.8} & \textbf{1{,}489} \\
\bottomrule
\end{tabular}
\\[2pt]
{\small $^\dagger$Stochastic: each cell averaged over repeated runs, inflating sweep
cost. $^\ddagger$$\beta$ must be re-tuned per task; $T$/top-$p$ fixed here.}
\caption{Hyperparameter and cost comparison (Qwen3-8B, MATH500, single H200;
$T{=}0.6$, top-$p{=}0.95$, top-$k{=}20$, $8$K context). ``Tuned'' counts hyperparameters
swept per benchmark (globally fixed design constants are uncounted, for every method); grid is
the search space; infer./sweep are MATH500 test/dev wall-clock. $d$ hidden, $|\mathcal{V}|$ vocab.}
\label{tab:cost}
\end{table}

\paragraph{Cross-architecture generalization.}
Table~\ref{tab:gen} reports the eight-model comparison at seed 46.
\ours{} improves Llama-3.2-3B by $5.0\pp$ on MATH500 and $3.3\pp$ on
IFEval, GLM-4-9B by $2.6\pp$ on IFEval, and Llama-3.1-8B by $3.1\pp$
on HumanEval. These benefits coexist with regressions in some
non-thinking configurations. For instance, Qwen3-8B loses $2.27\pp$ on
IFEval while improving the math and code tasks in thinking mode.
In the Qwen3-4B probes, the median norm is $0.001899$ during thinking
and $0.001201$ in the answer span. In the run without a thinking prompt,
it is $0.000059$. These measurements describe the scale of the signal
in the corresponding probes. For the larger Qwen3.5 models (27B dense
and 35B-A3B MoE), we reuse small-model settings without another search.
They use an 8K generation limit for AIME, HumanEval, and sanitized MBPP
(257 problems), and 4K for IFEval.

\paragraph{Transfer across tasks.}
On Qwen3-4B, using the MATH500 coefficient on HumanEval improves
accuracy by $3.05\pp$ ($[1.42,4.67]$). The MBPP coefficient on
MATH500 yields $0.42\pp$ ($[-0.17,1.00]$). In 1,000 bootstrap
resamples of the fixed MATH500 development outputs, $\alpha=0.02$
and $0.03$ are selected in 72.1\% and 21.3\% of resamples.
The resampling measures sensitivity to the composition of one development
set. In the standard within-family transfers, HumanEval uses MBPP
development data and AIME2025 uses MATH500 development data. The two
cross-task experiments above vary the source while keeping the target's
decoding configuration fixed.

\begin{table}[tb]
\centering
\setlength{\tabcolsep}{2.5pt}
\small
\begin{tabular}{lccccc}
\toprule
Model & MATH & AIME p@8 & MBPP & HEval & IFEval \\
\midrule
Qwen3-0.6B      & 65.25 & 30.00 & \textbf{38.40} & 51.22 & 60.77 \\
\,+\ours{}      & \textbf{68.25} & \textbf{40.00} & \textbf{38.40} & \textbf{52.39} & \textbf{61.68} \\
Qwen3-4B        & 87.00 & 66.67 & 71.60 & 81.71 & 77.78 \\
\,+\ours{}      & \textbf{87.50} & \textbf{73.33} & \textbf{72.60} & \textbf{87.20} & \textbf{79.82} \\
Qwen3-8B        & 83.75 & 70.00 & 69.00 & 85.98 & \textbf{82.54} \\
\,+\ours{}      & \textbf{84.25} & \textbf{76.67} & \textbf{71.00} & \textbf{87.20} & 80.27 \\
Llama-3.2-3B    & 44.50 & 0.00 & 48.60 & 48.17 & 66.36 \\
\,+\ours{}      & \textbf{49.50} & \textbf{3.33} & 48.60 & \textbf{48.78} & \textbf{69.69} \\
Llama-3.1-8B    & 47.00 & \textbf{10.00} & 58.60 & 59.15 & \textbf{72.27} \\
\,+\ours{}      & \textbf{48.00} & 6.67 & \textbf{59.60} & \textbf{62.20} & 71.35 \\
GLM-4-9B-Chat   & \textbf{51.50} & 3.33 & 60.60 & \textbf{67.68} & 66.73 \\
\,+\ours{}      & 49.50 & \textbf{10.00} & \textbf{62.80} & 66.85 & \textbf{69.32} \\
\midrule
Qwen3.5-27B     & -- & 96.67 & 91.83 & 90.24 & 84.13 \\
\,+\ours{}      & -- & 96.67 & \textbf{94.94} & \textbf{91.46} & \textbf{84.81} \\
Qwen3.5-35B-A3B & -- & 93.33 & 91.83 & \textbf{95.73} & 81.18 \\
\,+\ours{}      & -- & \textbf{96.67} & \textbf{93.39} & \textbf{95.73} & \textbf{84.81} \\
\bottomrule
\end{tabular}
\caption{Eight-model, three-family comparison (accuracy in \%, seed 46).
The two Qwen3.5 models reuse small-model settings. The Qwen3 rows in
Table~\ref{tab:main} report seed averages for the single-generation tasks.
Dashes mark unevaluated cells. Bold marks the better score within each pair.}
\label{tab:gen}
\end{table}

\subsection{Ablations}
We vary the signal, the injection site, and the scale of the update.

\paragraph{Signal and injection site.}
We cross the input and post-attention sites with the differential,
additive soft mixture, and norm-matched additive mixture
(Table~\ref{tab:placement}). On Qwen3-4B/HumanEval, all conditions use
three seeds, $K=8$, the MBPP-selected coefficient, and shared decoding
settings. Both moving the differential to the input and substituting
the norm-matched soft mixture after attention give 83.13\%, versus
86.79\% for \ours{}. The additive controls use no Cold Stop procedure.
The full Soft Thinking decoder is reported in Table~\ref{tab:main}.

\begin{table}[tb]
\centering
\begin{tabular}{lrr}
\toprule
Injected signal & Input & Post-attention \\
\midrule
Differential                  & 83.13 & \textbf{86.79} \\
Soft-add                      & 82.32 & 82.72 \\
Norm-matched soft-add         & 82.52 & 83.13 \\
\bottomrule
\end{tabular}
\caption{Signal and placement on Qwen3-4B/HumanEval.
Accuracy (\%) averaged over three seeds. Baseline decoding scores 81.91\%.
The post-attention differential and norm-matched soft-add have a median
injection-to-state norm ratio of 0.0011.}
\label{tab:placement}
\end{table}

\begin{figure}[tb]
\centering
\includegraphics[width=\columnwidth]{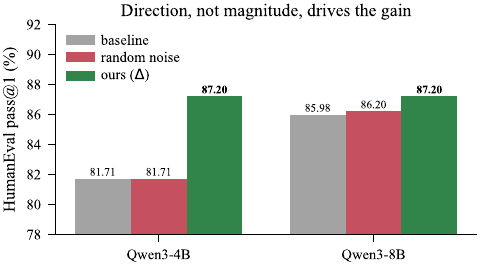}
\caption{Single-seed HumanEval accuracy with equal-norm random directions
and the original differential.}
\label{fig:ablation}
\end{figure}

\paragraph{Direction vs.\ magnitude.}
Replacing $\D$ with an equal-norm random direction moves single-seed
HumanEval by $+0.0$/$+0.2\pp$ (Qwen3-4B/8B), compared with
$+5.5$/$+1.2\pp$ for the differential (Fig.~\ref{fig:ablation}).
In the three-seed Qwen3-4B comparison, the gains are $+0.61\pp$ for a
direction from a different question in the same entropy bin,
$+1.42\pp$ after permuting candidate weights, and $-1.42\pp$ for the
reversed differential. All three controls use the differential norm as the
 target scale. RTI gains $+4.88\pp$. Permuting the weights
retains the candidate set but changes which offsets contribute most.
The same-entropy comparison tests whether a direction from another
question is comparably useful at a similar uncertainty level.

\paragraph{Single-block depth.}
We inject once per step at a single post-attention site, holding
the MBPP-selected coefficient and three HumanEval seeds fixed.
Table~\ref{tab:single-depth} reports a smaller gain at each
successively later site in the tested set. The injection-to-state
norm ratio also decreases with depth under the common coefficient.

\begin{table}[tb]
\centering
\begin{tabular}{lrr}
\toprule
Block & Gain (pp) & Median injection/state norm \\
\midrule
0 & $+4.88$ & 0.00110 \\
1 & $+2.44$ & 0.00098 \\
4 & $+1.02$ & 0.00081 \\
8 & $+0.20$ & 0.00062 \\
\bottomrule
\end{tabular}
\caption{Single-block post-attention injection on Qwen3-4B/HumanEval.
Gains are relative to ordinary decoding with the same seeds.}
\label{tab:single-depth}
\end{table}

\paragraph{Effect of $\alpha$ and top-$K$, and injection layer.}
A dev sweep of $\alpha$ and top-$K$ (Qwen3-0.6B, 4k context) keeps \ours{} above baseline at its
default ($K{=}8$, $\alpha{=}0.02$) on both MATH500 and MBPP. At $\alpha=0.02$, the MATH500 development score falls from 60.0\%
to 57.0\% to 53.0\% at $K=8$, 16, and 128. Across the
$\alpha=0.02$--$8$ sweep, layer-0 injection stays at or above the 54.80\%
baseline, peaking at 58.00\% with $\alpha=5$. All-layer injection peaks
at $\alpha=0.08$ and drops $1.6\pp$ below baseline at $\alpha=8$.
This sweep changes the number of injections as well as their placement. Restricting injection to the think phase beats
injecting throughout ($+3.2$ vs.\ $+2.6\pp$ on MATH500), consistent with the $1.58\times$
larger $\dnorm$ during reasoning (Fig.~\ref{fig:mechanism}c).

\paragraph{Sampled versus argmax anchor.}
In a separate MATH500 sweep, we sample the next token in every
condition and vary only the token used to center the differential.
With the coefficient selected separately for each anchor on
development data, the emitted-token anchor scores 66.75\% and
87.75\% on Qwen3-0.6B and 4B. The argmax anchor scores 64.00\%
and 86.50\%, compared with baseline scores of 65.25\% and 87.00\%.
This supports the emitted-token anchor in the main decoding experiments.
The geometric probes instead use the argmax anchor to characterize
the effect of concentration at the mode.

\subsection{Discussion: When Does \ours{} Help?}
The gains are most consistent on the Qwen3 thinking tasks. The
direction controls suggest that the current candidates carry information
that is useful in this setting. A possible explanation is that the update
helps the model recover promising continuations after an early choice.
Testing that explanation would require comparing trajectories under
matched prefixes.

On HumanEval, the paired intervals against ordinary decoding are
$[-1.02,2.24]$ for cross-question directions, $[-0.20,3.05]$ for
permuted weights, and $[-3.05,0.20]$ for reversed directions.
All three intervals include zero; the comparisons use the same
baseline rather than direct tests between direction conditions.

\section{Conclusion}
\ours{} carries the uncertainty differential $\D=\esoft-\ehard$ into
the post-attention state of the next decoding step. The intervention
uses one scalar, with a measured $12.7\%$ runtime overhead in the
Qwen3-8B MATH500 setup. Five-seed AIME2025 results show gains of
$6.67$--$10.00\pp$ in pass@8 across three model sizes. The HumanEval
controls distinguish the differential from an equally scaled soft
mixture under a common injection site.

\paragraph{Limitations and future directions.}
Cancellation can yield small updates at high entropy, and confidently
wrong tokens can also receive small updates. An update on the next
pass cannot revise the emitted token. Gains depend on the task and on
coefficient selection, with some regressions in non-thinking settings.
AIME2025 contains 30 independent questions even with five seeds.
Future work includes norm-based coefficient selection, temperature-
or rank-aware mixtures, and combining RTI with self-consistency under
fixed wall-clock budgets. We leave code execution
efficiency~\cite{gong2026trace,gong2026dseffi} to future evaluation.

\bibliography{refs}

\clearpage
\appendix
\section*{Technical Appendix}
\setcounter{figure}{0}
\setcounter{table}{0}
\setcounter{equation}{0}
\renewcommand{\thefigure}{A\arabic{figure}}
\renewcommand{\thetable}{A\arabic{table}}
\renewcommand{\theequation}{A\arabic{equation}}
\setcounter{topnumber}{5}
\setcounter{bottomnumber}{4}
\setcounter{totalnumber}{8}
\setcounter{dbltopnumber}{3}
\renewcommand{\textfraction}{0.10}
\renewcommand{\topfraction}{0.90}
\renewcommand{\bottomfraction}{0.80}
\renewcommand{\dbltopfraction}{0.90}
\setlength{\floatsep}{8pt plus 2pt minus 2pt}
\setlength{\textfloatsep}{9pt plus 2pt minus 2pt}
\setlength{\intextsep}{8pt plus 2pt minus 2pt}
\setlength{\dblfloatsep}{8pt plus 2pt minus 2pt}
\setlength{\dbltextfloatsep}{10pt plus 2pt minus 2pt}
\captionsetup{skip=5pt}
\section{A\quad Full Mechanism Evidence}
We collect per-position logits by replaying each model's own sampled HumanEval
outputs in a forward pass. For the entropy and norm probes below, we use the
top-$K$ distribution and take the argmax embedding as the anchor. In the
intervention itself the anchor is the emitted token (Algorithm~\ref{alg:resinj}).

\begin{figure*}[t]
\centering
\includegraphics[width=\textwidth,trim=0 0 0 27bp,clip]{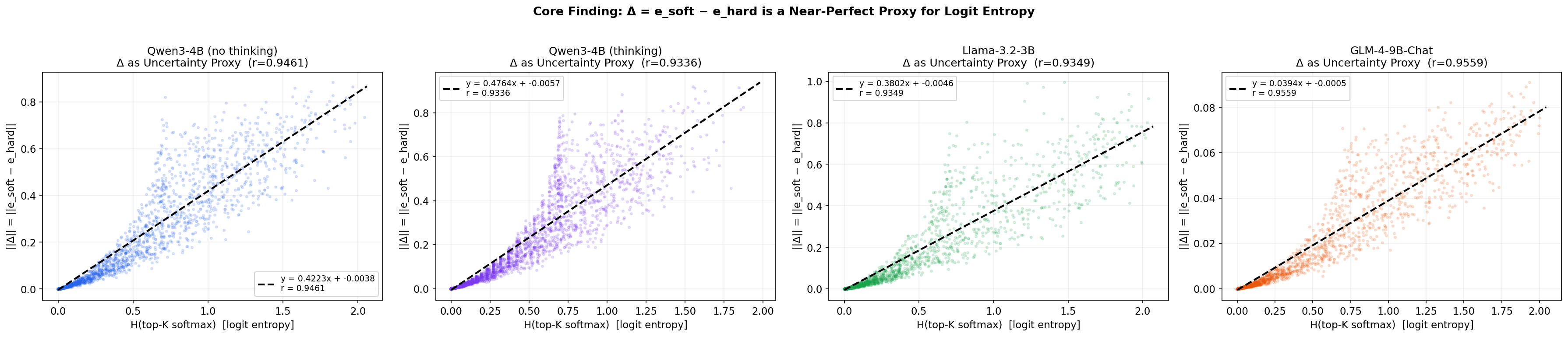}
\caption{Top-$K$ entropy and the argmax-anchored differential norm in the
four probe conditions. Pearson $r$ is computed using all positions in each condition.}
\label{fig:app_corr}
\end{figure*}

\paragraph{A.1\quad Entropy and the differential norm.}
Across 181,023 positions, top-$K$ entropy $H$ and $\dnorm$ have Pearson
correlations of $0.93$--$0.96$ and Spearman correlations of at least $0.995$
(Table~\ref{tab:corr}, Fig.~\ref{fig:app_corr}). Each condition covers
40 or 50 HumanEval trajectories.

\begin{table}[!htbp]
\centering
\caption{Pearson $r$ and Spearman $\rho$ between top-$K$ Shannon entropy and
the argmax-anchored differential norm.}
\label{tab:corr}
\small\setlength{\tabcolsep}{4pt}
\begin{tabular}{lrrrr}
\toprule
Model / condition & Prompts & Steps & $r$ & $\rho$ \\
\midrule
Qwen3-4B (no-thinking) & 50 & 58{,}809 & 0.9461 & 0.9972 \\
Qwen3-4B (thinking)    & 40 & 57{,}239 & 0.9336 & 0.9951 \\
Llama-3.2-3B           & 50 & 33{,}714 & 0.9349 & 0.9959 \\
GLM-4-9B-Chat          & 40 & 31{,}261 & 0.9559 & 0.9978 \\
\bottomrule
\end{tabular}
\end{table}

\paragraph{A.2\quad Typical update size.}
Table~\ref{tab:sparsity} reports the median $\dnorm$ and its ratio to the embedding norm.
The median norm is below $10^{-3}$ in all three conditions, so the correction
at a typical position is small.

\begin{table}[!htbp]
\centering
\caption{Natural sparsity of $\D$: median norm and median norm relative to $\|\ehard\|$.}
\label{tab:sparsity}
\small\setlength{\tabcolsep}{3pt}
\begin{tabular}{lcc}
\toprule
Model & median $\dnorm$ & median $\dnorm/\|\ehard\|$ \\
\midrule
Qwen3-4B (no-thinking) & 0.000059 & 0.000059 \\
Llama-3.2-3B  & 0.000863 & 0.000838 \\
GLM-4-9B-Chat & 0.000061 & 0.000693 \\
\bottomrule
\end{tabular}
\end{table}

\begin{figure*}[t]
\centering
\includegraphics[width=0.83\textwidth,trim=403bp 0 0 38bp,clip]{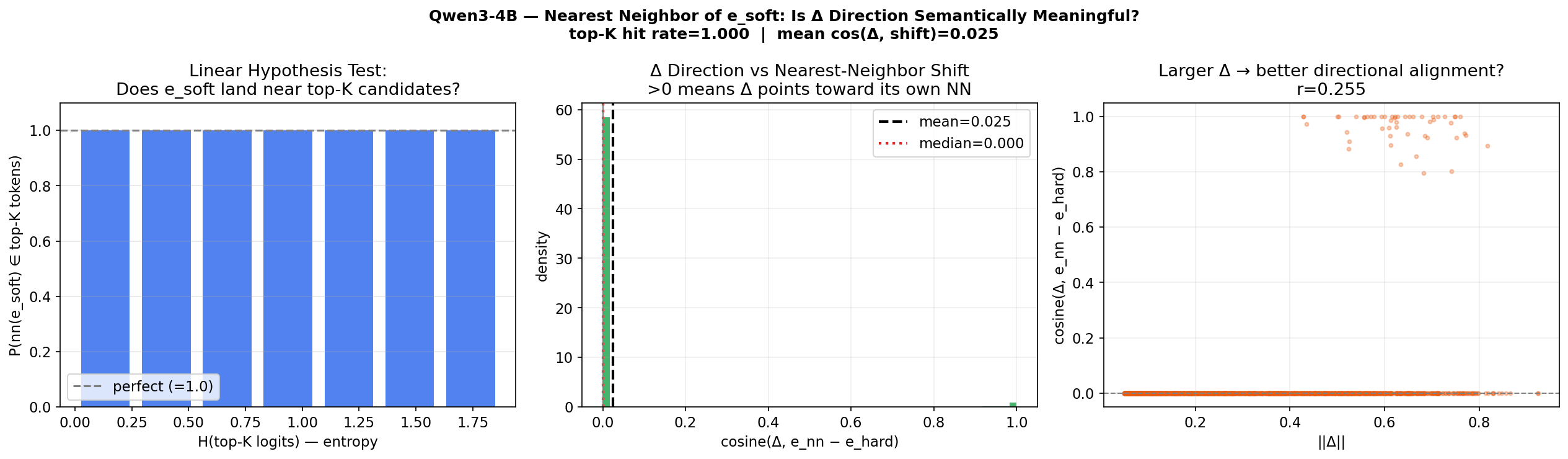}
\caption{Nearest-neighbor diagnostic for Qwen3-4B. We compare $\D$ with the
offset from the anchor to the cosine nearest neighbor of $\esoft$ in the
embedding table. The cosine is recorded as zero when the offset is zero.
The right panel plots this alignment against $\dnorm$ ($r=0.255$).}
\label{fig:app_nn}
\end{figure*}

\paragraph{A.3\quad Semantic coherence of candidates (P3).}
Table~\ref{tab:coherence} compares the mean pairwise cosine of the top-$K$ candidate
embeddings at high-entropy steps against random token sets of equal size. Because
embedding anisotropy differs across models, we report the candidate/random \emph{ratio}.
The candidate-to-random cosine ratios range from $1.4$ to $11.6$, and
candidate sets have the higher mean cosine in $68$--$100\%$ of retained
positions. Figure~\ref{fig:app_nn} shows a separate nearest-neighbor diagnostic.

\smallskip\noindent\textbf{Step selection.}
Since $\dnorm$ tracks $H$ ($r\ge0.93$; Appendix~A.1), we use $\dnorm$ as a surrogate for
Shannon entropy and retain the top-20\% steps by $\dnorm$ (i.e.\ steps whose $\dnorm$
exceeds the 80th percentile within each model's probe set). $n$ in the table is the
resulting step count. For each retained step we draw a random token set of size $K$
(seed 0) and compare its mean pairwise cosine to that of the top-$K$ candidates.

\begin{table}[!htbp]
\centering
\caption{Top-$K$ candidate semantic coherence vs.\ random tokens at high-entropy steps
(top-20\% by $\dnorm$; $n$ = step count after filtering).}
\label{tab:coherence}
\small
\setlength{\tabcolsep}{4pt}
\begin{tabular}{lccccc}
\toprule
Model & cand.\ cos & rand.\ cos & ratio & \%\,more & $n$ \\
\midrule
GLM-4-9B & 0.0590 & 0.0051 & $11.6\times$ & 100 & 288 \\
Qwen3-8B & 0.0968 & 0.0173 & $5.6\times$  & 100 & 1000 \\
Qwen3-4B & 0.1246 & 0.0883 & $1.4\times$  & 67.9 & 1000 \\
\bottomrule
\end{tabular}
\end{table}

\paragraph{A.4\quad Update magnitude by generation phase.}
Within thinking mode (Qwen3-4B), the think phase has $1.58\times$ larger median $\dnorm$
than the answer phase (Table~\ref{tab:phase}). Across modes, enabling thinking raises the
overall median $\dnorm$ by $31\times$ relative to no-thinking. This difference
motivates limiting injection to the thinking span for reasoning models.

\begin{table}[!htbp]
\centering
\caption{Phase analysis (Qwen3-4B). Top: within-thinking think vs.\ answer. Bottom:
thinking vs.\ no-thinking mode.}
\label{tab:phase}
\small\setlength{\tabcolsep}{3pt}
\begin{tabular}{lcccc}
\toprule
Phase & tokens & median $\dnorm$ & median $H$ & mean top-1 \\
\midrule
think  & 51{,}999 & 0.001899 & 0.0126 & 0.908 \\
answer & 5{,}240  & 0.001201 & 0.0089 & 0.894 \\
ratio  & --       & $1.58\times$ & $1.42\times$ & -- \\
\midrule
no-thinking & 58{,}809 & 0.000059 & 0.0007 & 0.922 \\
thinking    & 57{,}239 & 0.001844 & 0.0121 & 0.907 \\
ratio       & --       & $31\times$ & $17\times$ & -- \\
\bottomrule
\end{tabular}
\end{table}

\paragraph{A.4.1\quad Non-thinking settings.}
RTI improves IFEval on Llama-3.2-3B, GLM-4-9B, and Qwen3.5-35B-A3B
(Table~\ref{tab:gen}), though some non-thinking configurations regress.
In the Qwen3-4B no-thinking probe, the median entropy is $0.0007$ nats and
the mean top-1 mass is $0.922$. Table~\ref{tab:phase} shows that the typical
differential is much smaller in this mode. An update can still change the
continuation at the subset of positions with substantial alternative mass.

\paragraph{A.5\quad Differential norms and trajectory correctness.}
In a separate probe of 160 HumanEval trajectories, the mean trajectory
$\dnorm$ for incorrect and correct outputs differs by $0.20$ standard
deviations after $z$-normalization (Welch $t=1.06$, $p=0.293$). This probe
finds no clear separation by correctness. The examples in Appendix~B
illustrate the types of decisions that contribute to the high-norm tail.

\section{B\quad Qualitative High-$\dnorm$ Examples}
Large-norm positions often occur at near-synonyms, discourse markers, and
formatting decisions. Table~\ref{tab:qual} shows examples from four models,
including GLM's Chinese-language outputs.

\begin{table}[!htbp]
\centering
\caption{Examples of high-$\dnorm$ positions in HumanEval. Each row shows
the preceding context and a subset of the top-ranked next tokens.}
\label{tab:qual}
\setlength{\tabcolsep}{3pt}
\small
\begin{tabular}{p{0.25\columnwidth}p{0.55\columnwidth}c}
\toprule
Model & context $\to$ \{candidates\} & $\dnorm$ \\
\midrule
Qwen3-4B & \dots correct. But $\to$ \{wait, perhaps, maybe, let\} & 0.90 \\
Qwen3-4B & This solution is $\to$ \{both, robust, clean, optimal\} & 0.86 \\
Qwen3-8B & \dots take advantage of \dots and $\to$ \{basic, simple, straightforward\} & 1.52 \\
Qwen3-8B & the goal is to $\to$ \{construct, return, insert, create\} & 1.49 \\
Llama-3.2-3B & assert filter(\dots,'$\to$\{ab, apple, abc, ap\} & 0.99 \\
GLM-4-9B & \dots \textit{[zh: ``this function'']} $\to$ \textit{[zh: ``judge, return, need, use'']} (zh) & 0.09 \\
\bottomrule
\end{tabular}
\end{table}

\section{C\quad Experimental Configuration}

\paragraph{Decoding and injection settings.}
All methods share the standard decoding settings in
Table~\ref{tab:app-decode}, where $T$ is temperature, $p$ is the top-$p$
cutoff, and Pen.\ is the presence penalty.
The standard seed-46 runs use vLLM in \emph{enforce\_eager} mode and a
batch size of $128$, with seed $46$ for engine initialization and sampling.
The Qwen3 comparison repeats the single-generation tasks over seeds 46--48.
The repeated AIME2025 evaluation uses seeds 46--50 with the MATH500
development coefficient held fixed (Tables~\ref{tab:aime} and~\ref{tab:aime-by-seed}).
For \ours{}: injection at layer~0, $K{=}8$; thinking models (Qwen3) use
thinking mode and think-phase injection on reasoning tasks;
non-thinking models and IFEval use injection throughout generation.

\begin{table}[!htbp]
\centering
\caption{Standard decoding settings. $n$ is the benchmark size and
Dev source is the development split used for coefficient selection.
All runs use top-$k=20$ and generate one sample per item, except
AIME2025, which generates eight. Qwen3 uses thinking mode except on IFEval.}
\label{tab:app-decode}
\small
\setlength{\tabcolsep}{2pt}
\begin{tabular}{lr lrrrr l}
\toprule
Benchmark & $n$ & Dev source & Limit & $T$ & $p$ & Pen. & Metric \\
\midrule
HumanEval & 164 & MBPP    & 4096  & 0.6 & 0.95 & 0.0 & pass@1 \\
MATH500   & 500 & MATH500 & 8192  & 0.6 & 0.95 & 0.0 & accuracy \\
IFEval    & 541 & IFEval  & 4096  & 0.7 & 0.80 & 1.5 & accuracy \\
MBPP      & 500 & MBPP    & 4096  & 0.6 & 0.95 & 0.0 & pass@1 \\
AIME2025  & 30  & MATH500 & 16384 & 0.7 & 0.80 & 1.5 & pass@8 \\
\bottomrule
\end{tabular}
\end{table}

\paragraph{Split policy.}
Split policy: MATH500 uses a seed-fixed (seed $42$) 100/400 dev/test split; IFEval uses a
seed-fixed (seed $42$) 100/441 dev/test split; MBPP follows the official split (90 dev /
official test). $\alpha$ is selected on each benchmark's dev set and all reported numbers
are on the held-out test. AIME2025 ($n{=}30$) reuses the MATH500-selected $\alpha^\star$
and is evaluated on all $30$ problems with $N{=}8$; HumanEval reuses the MBPP-selected
$\alpha^\star$ and is evaluated on the full $164$-problem test set.

\paragraph{Hardware and inference setup.}
All experiments were conducted on dual NVIDIA H200 GPUs (141GB GPU memory each) using vLLM
v0.19.0. The wall-clock timings in Table~\ref{tab:cost} use a single H200.

\section{D\quad Hyperparameter Selection and Baseline Alignment}

\paragraph{Our method.}
\ours{} has a single hyperparameter $\alpha$; the soft-mixture width $K$ is fixed at $8$
throughout and not tuned. We sweep $\alpha\in\{0.02,0.03,0.5,1,3,5\}$ on the dev split (an
$\alpha{=}0$ cell---the unmodified baseline---was also run as a sanity anchor and was never
dev-selected on any (model, benchmark) cell), and
additionally sweep top-$K\in\{8,16,128\}$ to confirm the $K{=}8$ default
(Table~\ref{tab:sweep-math}): at the $K{=}8$ default \ours{} is above baseline on both
MATH500 and MBPP; $K{=}8$ is the best $K$ on both, and larger $K$ or off-default $\alpha$
degrade gently (a few cells dip to or below baseline).

\begin{table}[!htbp]
\centering
\caption{Dev sweep of top-$K\times\alpha$ at layer~0 (Qwen3-0.6B, 4k context). Each cell is
MATH500-dev ($100$ ex., baseline $54.80$) / MBPP-dev ($90$ ex., baseline $37.78$). The
$K{=}8$ default exceeds baseline on both; $K{=}8$ is best on both tasks. Default: $K{=}8$,
$\alpha{=}0.02$.}
\label{tab:sweep-math}
\small
\setlength{\tabcolsep}{4pt}
\begin{tabular}{lccc}
\toprule
& $\alpha{=}0.02$ & $\alpha{=}0.5$ & $\alpha{=}1$ \\
\midrule
$K{=}8$   & \textbf{60.00} / \textbf{40.00} & 52.00 / 40.00 & 59.00 / 40.00 \\
$K{=}16$  & 57.00 / 35.56 & 56.00 / 33.33 & 56.00 / 37.78 \\
$K{=}128$ & 53.00 / 37.78 & 53.00 / 37.78 & 54.00 / 37.78 \\
\bottomrule
\end{tabular}
\end{table}

\begin{table}[!htbp]
\centering
\caption{$\alpha$ sweep at $K{=}8$, IFEval-dev (Qwen3-0.6B no-thinking, 100 ex., baseline
$59.00$). Selected: $\alpha{=}0.03$.}
\label{tab:sweep-if}
\small
\begin{tabular}{lccc}
\toprule
& $\alpha{=}0.03$ & $\alpha{=}0.5$ & $\alpha{=}1$ \\
\midrule
dev acc.\ & \textbf{62.00} & 59.00 & 59.00 \\
\bottomrule
\end{tabular}
\end{table}

\paragraph{Compared methods (aligned to their papers).}
For a fair comparison, every method---including all baselines---is grid-searched on the dev
split over the hyperparameter ranges prescribed in its own paper, and each task is reported
with its dev-best configuration on held-out test. The grids are:
\emph{Soft Thinking}~\cite{zhang2025softthinkingunlockingreasoning}: top-$n{\in}\{5,10,15,20,30\}$, Cold-Stop
entropy threshold $\tau{\in}\{0.01,0.05,0.1,0.2\}$, and Cold-Stop patience $k$ (consecutive
low-entropy steps) ${\in}\{128,256,512,1024\}$---an $80$-cell grid.
\emph{Gumbel-Softmax}~\cite{wu2025llmssinglethreadedreasonersdemystifying}: Dirichlet scaling
$\gamma{\in}\{1,2,\dots,10\}$ and Gumbel temperature $\tau{\in}\{0.3,0.4,\dots,0.9\}$---a $70$-cell
grid; being stochastic, each cell is averaged over repeated runs.
\emph{MOI}~\cite{zhuang2025textgenerationdiscretetoken}: input-mixing coefficient
$\beta\in\{0.25,0.5,1,2,4,8\}$ (Table~\ref{tab:moi}), $6$ cells, with $T$/top-$p$ fixed to the
benchmark settings; each task is reported with its dev-best $\beta$.
\ours{} sweeps a single scalar $\alpha\in\{0.02,0.03,0.5,1,3,5\}$ ($6$ cells, $K$ fixed).
Table~\ref{tab:cost} reports sweep times. Table~\ref{tab:main} compares the resulting test scores.

\begin{table}[!htbp]
\centering
\caption{MOI $\beta$ grid search (Qwen3-0.6B dev), following the protocol of
\protect\citeauthor{zhuang2025textgenerationdiscretetoken}~\protect\shortcite{zhuang2025textgenerationdiscretetoken}. Dev-best in bold; the selected $\beta$ is then used on
test.}
\label{tab:moi}
\small
\setlength{\tabcolsep}{3pt}
\begin{tabular}{lccccccc}
\toprule
$\beta$ & base & 0.25 & 0.5 & 1 & 2 & 4 & 8 \\
\midrule
MATH500 & 68.00 & 66.00 & \textbf{71.00} & 65.00 & 63.00 & 68.00 & 66.00 \\
MBPP    & 37.78 & \textbf{40.00} & 34.44 & 37.78 & 31.11 & 36.67 & 31.11 \\
\bottomrule
\end{tabular}
\end{table}

\section{E\quad Additional Results}

\paragraph{E.1\quad Full fix/break analysis.}
Table~\ref{tab:fixbreak-full} reports fix/break results on HumanEval and IFEval.
Fix\% measures the fraction of baseline-wrong items that RTI corrects; Break\% measures
the fraction of baseline-correct items that RTI disrupts; both denominators differ, so
the ratio reflects relative rates, not absolute counts.
Fix\% exceeds Break\% in each cell. Table~\ref{tab:paired} reports paired
transition counts and confidence intervals for the three-seed Qwen3-4B
evaluation.

\begin{table}[!htbp]
\centering
\caption{Complete fix/break analysis. Fix\% = fraction of baseline-wrong items that RTI corrects;
Break\% = fraction of baseline-correct items that RTI disrupts. The two denominators differ,
so Ratio $=$ Fix\%/Break\% reflects relative rates.}
\label{tab:fixbreak-full}
\small
\begin{tabular}{llccc}
\toprule
Benchmark & Model & Fix\% & Break\% & Ratio \\
\midrule
HumanEval & Qwen3-4B & 46.7 & 3.7 & $12.6\times$ \\
HumanEval & Qwen3-8B & 47.8 & 6.4 & $7.5\times$  \\
IFEval    & Qwen3-4B & 20.4 & 3.2 & $6.4\times$  \\
IFEval    & Qwen3-8B & 11.7 & 5.2 & $2.3\times$  \\
\bottomrule
\end{tabular}
\end{table}

\paragraph{E.2\quad Equal-norm random-direction ablation.}
Table~\ref{tab:rn-full} gives the full direction-only ablation matrix, and
Figure~\ref{fig:ablation} visualizes it. The matched-norm random direction
changes HumanEval accuracy by $0.0$ and $0.2\pp$ on the two models,
compared with $5.5$ and $1.2\pp$ for the differential.

\begin{table}[!htbp]
\centering
\caption{Direction-only ablation: baseline vs.\ equal-norm random direction vs.\ \ours{}.}
\label{tab:rn-full}
\small
\setlength{\tabcolsep}{3pt}
\begin{tabular}{llccc}
\toprule
Benchmark & Model & base & random dir.\ & \ours{} \\
\midrule
HumanEval & Qwen3-4B & 0.817 & 0.817 ($+0.0$) & \textbf{0.872 ($+5.5$)} \\
HumanEval & Qwen3-8B & 0.860 & 0.862 ($+0.2$) & \textbf{0.872 ($+1.2$)} \\
\bottomrule
\end{tabular}
\end{table}

\paragraph{E.3\quad AIME2025 pass@8 at seed 46.}
Table~\ref{tab:app-aime} reports the seed-46 baseline and RTI results,
including the non-thinking models. Each score is the percentage of the
30 questions solved by at least one of eight samples. Tables~\ref{tab:aime}
and~\ref{tab:aime-by-seed} give the five-seed Qwen3 results.

\begin{table}[!htbp]
\centering
\caption{AIME2025 pass@8 (\%, seed 46, 16K token limit).}
\label{tab:app-aime}
\small
\setlength{\tabcolsep}{3pt}
\begin{tabular}{lrr}
\toprule
Model & Baseline & \ours{} \\
\midrule
Qwen3-0.6B & 30.00 & \textbf{40.00} \\
Qwen3-4B   & 66.67 & \textbf{73.33} \\
Qwen3-8B   & 70.00 & \textbf{76.67} \\
GLM-4-9B   & 3.33  & \textbf{10.00} \\
Llama-3.2-3B & 0.00 & \textbf{3.33} \\
Llama-3.1-8B & \textbf{10.00} & 6.67 \\
\bottomrule
\end{tabular}
\end{table}

\paragraph{E.4\quad Layer and phase ablation.}
Table~\ref{tab:layer-full} reports the best coefficient for each configuration
and the results at $\alpha=8$ where evaluated. The best all-layer,
thinking-only setting reaches $56.20$, compared with $58.00$ for layer~0.
At $\alpha=8$, the all-layer result drops below the $54.80$ baseline, while
layer~0 stays above it.

\begin{table}[!htbp]
\centering
\caption{Layer and phase ablation at the best measured $\alpha$ and at $\alpha=8$ (MATH500, Qwen3-0.6B, baseline $54.80$, $K{=}8$, 4k).}
\label{tab:layer-full}
\small
\begin{tabular}{lccc}
\toprule
Configuration & best $\alpha$ & best acc & $\alpha{=}8$ \\
\midrule
layer-0, think          & 5    & \textbf{58.00} & 55.40 \\
layer-0, think+answer    & 5    & 57.40 & -- \\
all layers, think       & 0.08 & 56.20 & 53.20 \\
all layers, think+answer & 0.08 & 52.80 & -- \\
\bottomrule
\end{tabular}
\end{table}

\paragraph{E.5\quad Scaling to larger and mixture-of-experts models.}
Because emergent reasoning and the shape of the next-token distribution can change with
scale, we check whether the mechanism behind \ours{}, an intrinsically sparse $\D$ whose
norm tracks entropy, still holds beyond the ${<}10$B regime of the main tables. We evaluate
two additional models with the small-model settings transferred unchanged, without any
re-search ($\alpha{=}0.02$/$0.03$, $K{=}8$, layer~0): a dense Qwen3.5-27B and a mixture-of-experts
Qwen3.5-35B-A3B ($35$B total, $3$B active per token). We report AIME2025, MBPP (sanitized
$257$-problem set), and HumanEval in thinking mode ($8$K) and IFEval in no-thinking mode ($4$K), matching the phase policy of the
main paper. MATH500 is omitted: both models are near-saturated on it at this scale, leaving
too little headroom for a meaningful baseline/\ours{} comparison.

\begin{table}[!htbp]
\centering
\caption{\textbf{Large-model and MoE ablation} under the transferred config. AIME2025 (p@8),
MBPP (sanitized, $257$ problems), and HumanEval use thinking mode ($8$K); IFEval uses no-thinking mode ($4$K). Bold marks
the better of each baseline/\ours{} pair. MATH500 is omitted (near-saturated at this scale).}
\label{tab:largemodel}
\small
\setlength{\tabcolsep}{4pt}
\begin{tabular}{lcccc}
\toprule
Model & AIME p@8 & MBPP & HEval & IFEval \\
\midrule
Qwen3.5-27B          & 96.67 & 91.83 & 90.24 & 84.13 \\
\,+\ours{}           & 96.67 & \textbf{94.94} & \textbf{91.46} & \textbf{84.81} \\
Qwen3.5-35B-A3B      & 93.33 & 91.83 & \textbf{95.73} & 81.18 \\
\,+\ours{}           & \textbf{96.67} & \textbf{93.39} & \textbf{95.73} & \textbf{84.81} \\
\bottomrule
\end{tabular}
\end{table}

The intrinsic sparsity and $\dnorm$--$H$ coupling of $\D$ persist at this scale: on the
dense 27B model \ours{} improves MBPP ($+3.1\pp$), HumanEval ($+1.2\pp$), and IFEval
($+0.7\pp$) and holds AIME2025 pass@8 at $96.67$; on the 35B-A3B MoE it improves AIME2025
($+3.3\pp$ p@8), MBPP ($+1.6\pp$), and IFEval ($+3.6\pp$) and leaves the already-saturated
HumanEval unchanged ($95.73$, no regression).

We repeat the norm diagnostics on HumanEval for both models
(Table~\ref{tab:largedelta}). The two Pearson correlations fall within the
range observed in Appendix~A.1. The median relative norm is
$5.4\times10^{-5}$ on the dense 27B model and $4.1\times10^{-4}$ on the MoE.

\begin{table}[!htbp]
\centering
\caption{Differential-norm diagnostics for the two larger models
on HumanEval in thinking mode. Both norm columns report medians.}
\label{tab:largedelta}
\footnotesize\setlength{\tabcolsep}{1.8pt}
\begin{tabular}{lcccc}
\toprule
Model & steps & $r(\dnorm,H)$ & $\dnorm$ & $\dnorm/\|\ehard\|$ \\
\midrule
Qwen3.5-27B     & 24{,}907 & 0.9502 & 0.000054 & 0.000054 \\
Qwen3.5-35B-A3B & 22{,}613 & 0.9418 & 0.000419 & 0.000410 \\
\bottomrule
\end{tabular}
\end{table}

\paragraph{E.6\quad Across-seed standard deviations.}
Table~\ref{tab:main-std} adds standard deviations to Table~\ref{tab:main}
for MATH500, MBPP, and HumanEval, using seeds 46--48. AIME2025 uses the
seed-46 pass@8 scores for comparing methods. The five-seed results for
ordinary decoding and RTI are in Table~\ref{tab:aime}.

\begin{table}[!htbp]
\centering
\caption{Qwen3 benchmark comparison (\%). MATH500, MBPP, and HumanEval
report mean $\pm$ standard deviation across seeds 46--48. AIME2025
reports pass@8 at seed 46. Bold marks the highest scores within each model.}
\label{tab:main-std}
\small
\setlength{\tabcolsep}{2pt}
\begin{tabular}{llcccc}
\toprule
& Method & MATH500 & AIME & MBPP & HEval \\
\midrule
\rotatebox{90}{0.6B}
& baseline      & 65.42\,{$\pm$0.63} & 30.00 & 38.13\,{$\pm$0.81} & 50.81\,{$\pm$0.94} \\
& Soft Thinking & 65.58\,{$\pm$0.95} & 20.00 & \textbf{39.33\,{$\pm$0.70}} & 51.36\,{$\pm$0.86} \\
& Gumbel        & 65.33\,{$\pm$0.88} & 33.33 & 38.07\,{$\pm$0.90} & 51.42\,{$\pm$0.79} \\
& MOI           & 67.08\,{$\pm$0.52} & 30.00 & 35.93\,{$\pm$0.83} & \textbf{53.25\,{$\pm$0.68}} \\
& \ours{}       & \textbf{68.08\,{$\pm$0.38}} & \textbf{40.00} & 38.53\,{$\pm$0.64} & 52.64\,{$\pm$0.71} \\
\midrule
\rotatebox{90}{4B}
& baseline      & 86.83\,{$\pm$0.29} & 66.67 & 71.33\,{$\pm$0.61} & 81.91\,{$\pm$0.86} \\
& Soft Thinking & 85.23\,{$\pm$0.63} & 66.67 & 67.87\,{$\pm$0.83} & 83.94\,{$\pm$0.35} \\
& Gumbel        & 84.92\,{$\pm$1.01} & \textbf{73.33} & 68.27\,{$\pm$0.87} & 83.13\,{$\pm$0.93} \\
& MOI           & 86.17\,{$\pm$0.38} & \textbf{73.33} & 71.67\,{$\pm$0.50} & 84.55\,{$\pm$0.61} \\
& \ours{}       & \textbf{87.42\,{$\pm$0.14}} & \textbf{73.33} & \textbf{72.33\,{$\pm$0.42}} & \textbf{86.79\,{$\pm$0.70}} \\
\midrule
\rotatebox{90}{8B}
& baseline      & 83.58\,{$\pm$0.52} & 70.00 & 69.13\,{$\pm$0.70} & 85.57\,{$\pm$0.53} \\
& Soft Thinking & 82.75\,{$\pm$0.90} & 66.67 & 69.00\,{$\pm$0.72} & 82.52\,{$\pm$1.10} \\
& Gumbel        & 83.46\,{$\pm$0.63} & 70.00 & 69.47\,{$\pm$0.61} & 79.17\,{$\pm$1.44} \\
& MOI           & 83.92\,{$\pm$0.38} & 73.33 & \textbf{73.53\,{$\pm$0.46}} & 84.35\,{$\pm$0.70} \\
& \ours{}       & \textbf{84.17\,{$\pm$0.29}} & \textbf{76.67} & 71.13\,{$\pm$0.50} & \textbf{86.99\,{$\pm$0.53}} \\
\bottomrule
\end{tabular}
\end{table}

\FloatBarrier
\section{F\quad Derivations for P1--P3}

\paragraph{P1 (Anchor mass and update magnitude).}
Write $q(v)$ for the renormalized top-$K$ weights, extended by zero to the
rest of the vocabulary, and let $a$ be the emitted token. With
$\epsilon=1-q(a)$, the anchor's contribution to the sum vanishes:
\begin{align}
\D(a) &= \sum_v q(v)\bigl(E[v]-E[a]\bigr) \notag\\
      &= \sum_{v\ne a} q(v)\bigl(E[v]-E[a]\bigr).
\label{eq:app-anchor}
\end{align}
For $d_v=\|E[v]-E[a]\|$, the triangle inequality gives
\begin{equation}
\|\D(a)\|\leq\sum_{v\ne a}q(v)d_v
          \leq \epsilon D_{\max},
\label{eq:app-bound}
\end{equation}
where $D_{\max}=\max_{u,v}\|E[u]-E[v]\|$. At $\epsilon>0$ the middle
term is $\epsilon$ times the weighted mean of the alternative offset
lengths. This mean may vary across positions, and offsets can cancel.
For example, two equally weighted alternatives with opposite offsets
contribute zero to $\D$, even when their combined mass is large.

\emph{Sampling the anchor.}
If $a\sim\pi$ at the current decoding state, averaging the last inequality
with respect to $\pi$ gives
\begin{align}
\mathbb E_{a\sim\pi}\|\D(a)\|
&\leq D_{\max}\sum_v \pi(v)(1-q(v)) \notag\\
&= D_{\max}\Bigl(1-\sum_v\pi(v)q(v)\Bigr).
\label{eq:app-sample}
\end{align}
This expression includes anchors outside the mixture, where $q(a)=0$.
When $\pi=q$, it becomes $D_{\max}G(q)$, where
$G(q)=1-\sum_vq(v)^2$ is Gini impurity. The overlap form applies
when sampling uses a different distribution from the mixture.

\begin{samepage}
\emph{Entropy along a fixed family of distributions.}
For $\epsilon>0$, define $r(v)=q(v)/\epsilon$ on $v\ne a$ and let
$H_r=-\sum_{v\ne a}r(v)\log r(v)$. Substituting $q(a)=1-\epsilon$ and
$q(v)=\epsilon r(v)$ into the Shannon entropy gives

\end{samepage}
\begin{align}
H(q)={}&-(1-\epsilon)\log(1-\epsilon) \notag\\
       &-\epsilon\log\epsilon+\epsilon H_r .
\label{eq:app-entropy}
\end{align}
Holding $r$ fixed, the derivative for $0<\epsilon<1$ is
\[
\frac{dH}{d\epsilon}=\log\frac{1-\epsilon}{\epsilon}+H_r .
\]
If $a$ remains modal, $\epsilon\max_v r(v)\leq1-\epsilon$. Since
$H_r\geq-\log(\max_v r(v))$, the derivative is nonnegative on this
interval. The argument holds along this fixed family. Across positions,
both the distribution of alternatives and their embedding geometry can
change. Appendix~A.1 measures the entropy--norm association in that setting.

\paragraph{P2 (First-order effect of direction).}
Let $g$ be a scalar downstream readout differentiable at the residual
state $h$, and write $w=\nabla g(h)$. For a perturbation $\delta$,
\[
g(h+\delta)-g(h)=w^\top\delta+o(\|\delta\|).
\]
At fixed magnitude $s$ with $\delta=s\hat u$, the linear term is
$s\langle w,\hat u\rangle$. For isotropic $\hat u$, symmetry gives
\begin{align}
\mathbb E[w^\top\delta\mid h,s]&=0,\\
\operatorname{Var}(w^\top\delta\mid h,s)&=\frac{s^2}{d}\|w\|^2,
\label{eq:app-random}
\end{align}
where $d$ is the residual dimension and
$\mathbb E[\hat u\hat u^\top]=I/d$. Higher-order terms can affect the
readout. For the differential, the linear term is $\alpha w^\top\D$,
whose sign and magnitude depend on the state and readout. Appendix~E.2
reports the matched-norm experiment.

\paragraph{P3 (Weighted centroid of the alternatives).}
For $\epsilon>0$ let $c=\epsilon^{-1}\sum_{v\ne a}q(v)E[v]$.
Expanding the squared distance around $c$ gives
\begin{align}
\sum_{v\ne a}q(v)\|u-E[v]\|^2
={}&\epsilon\|u-c\|^2 \notag\\
   &+\sum_{v\ne a}q(v)\|c-E[v]\|^2 .
\label{eq:app-centroid}
\end{align}
The cross term vanishes because $\sum_{v\ne a}q(v)(c-E[v])=0$.
Thus $c$ uniquely minimizes the weighted squared distance, and
\[
\esoft=(1-\epsilon)E[a]+\epsilon c,\qquad
\D=\epsilon(c-E[a]).
\]
The differential scales the displacement to the alternative centroid by
the total alternative mass. At $\epsilon=0$, the differential is zero.

\newpage
\section{G\quad Generation Length on MATH500}

Table~\ref{tab:token} reports mean total generated tokens on MATH500 for
the three Qwen3 thinking models with an $8{,}192$-token generation limit.
These measurements come from a dedicated run using the main experiment
settings. The counts cover the full generation, including the answer.

\begin{table}[!htbp]
\centering
\caption{Token efficiency on MATH500 (thinking models, max\_tokens$=$8{,}192,
$T{=}0.6$, top-$p{=}0.95$, top-$k{=}20$). Avg.\ total tokens per generation;
$\Delta$ is relative to that model's baseline. On Qwen3-8B we also compare the
competing inference-time methods.}
\label{tab:token}
\footnotesize
\setlength{\tabcolsep}{3pt}
\begin{tabular}{llc}
\toprule
Model & Cond. & Avg.\ total tok \\
\midrule
Qwen3-0.6B & base    & 3{,}731 \\
Qwen3-0.6B & +\ours{} & \textbf{3{,}599} ($-3.5\%$) \\
\midrule
Qwen3-4B   & base    & 3{,}831 \\
Qwen3-4B   & +\ours{} & \textbf{3{,}803} ($-0.7\%$) \\
\midrule
Qwen3-8B   & base           & 4{,}183 \\
Qwen3-8B   & +\ours{}       & \textbf{4{,}144} ($-0.9\%$) \\
Qwen3-8B   & MOI            & 4{,}161 ($-0.5\%$) \\
Qwen3-8B   & Soft Thinking  & 4{,}330 ($+3.5\%$) \\
Qwen3-8B   & Gumbel-Softmax & 4{,}390 ($+4.9\%$) \\
\bottomrule
\end{tabular}
\end{table}

RTI reduces mean generation length by $0.7$--$3.5\%$ across the three
models. On Qwen3-8B, MOI also uses fewer tokens than ordinary decoding,
while Soft Thinking and Gumbel-Softmax use more. Table~\ref{tab:cost}
reports wall-clock cost separately.

\section{H\quad Ablation: Sampled vs.\ Argmax Anchor}

This ablation uses the same decoding policy for both anchor choices
($T=0.6$, top-$p=0.95$, top-$k=20$). It varies the embedding used as
$\ehard$: either the token sampled and appended to the sequence or the
argmax token at that position. Coefficients are selected separately on
the development split. On the test split, the sampled anchor gains
$1.50\pp$ on Qwen3-0.6B and $0.75\pp$ on Qwen3-4B. The argmax anchor
scores below the baseline on both models (Table~\ref{tab:sampling-vs-argmax}).

\begin{table}[!htbp]
\centering
\caption{Sampled vs.\ argmax anchor for $\ehard$ on MATH500 ($8$k context, layer-0, $K{=}8$, $\alpha$
tuned on dev; both decode under $T{=}0.6$, top-$p{=}0.95$, top-$k{=}20$).}
\label{tab:sampling-vs-argmax}
\small
\begin{tabular}{llccc}
\toprule
Model & Strategy & $\alpha^\star$ & Dev & Test \\
\midrule
Qwen3-0.6B & baseline & -- & 68.00 & 65.25 \\
& sampled & 0.5 & 70.00 & \textbf{66.75} \\
& argmax & 0.02 & 70.00 & 64.00 \\
\midrule
Qwen3-4B & baseline & -- & 85.00 & 87.00 \\
& sampled & 3.0 & 87.00 & \textbf{87.75} \\
& argmax & 1.0 & 86.00 & 86.50 \\
\bottomrule
\end{tabular}
\end{table}

\end{document}